\documentclass[runningheads]{llncs}
\usepackage[T1]{fontenc}
\usepackage{url}
\usepackage{graphicx}
\usepackage{amssymb}
\usepackage{graphicx}%
\usepackage{multirow}%
\usepackage{amsmath,amssymb,amsfonts}%
\usepackage{mathrsfs}%
\usepackage[title]{appendix}%
\usepackage{ragged2e}
\usepackage{xcolor}%
\usepackage{textcomp}%
\usepackage{manyfoot}%
\usepackage{booktabs}%
\usepackage{caption}
\usepackage{subcaption}
\usepackage{algorithm2e}%
\usepackage{lipsum}
\usepackage{mwe}
\usepackage{algorithmicx}%
\usepackage{algpseudocode}%
\usepackage{listings}%
\usepackage{float} % Required for 'H' specifier
\usepackage{hyperref}
\usepackage{soul}
\newcommand{\orcid}[1]{\textsuperscript{%
    \href{https://orcid.org/#1}{\hspace*{-0.02em}\includegraphics[width=1em]{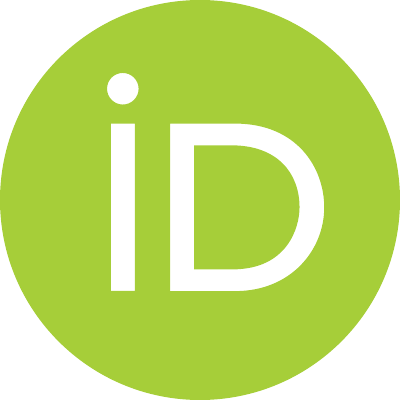}}\hspace*{-0.25em}%
    }}

\begin{document}
\title{Unveiling Depression on Social Media: Active Learning with Human-in-the-Loop Labeling for Mental Health Data Annotation and Analysis}
\titlerunning{Unveiling Depression on Social Media}
\author{Mohsinul Kabir\thanks{Corresponding Author}\orcid{0000-0001-5899-6355} \and
Faria Binte Kader\orcid{0000-0002-2383-9912} \and
Nafisa Hossain Nujat \and 
Tasmia Binte Sogir\orcid{0000-0001-7728-5532} \and
Fatin Abrar Shams \and
Hasan Mahmud\orcid{0000-0003-4375-6943} \and 
Kamrul Hasan}
\authorrunning{Kabir et al.}
\institute{Department of Computer Science and Engineering\\ Islamic University of Technology, Dhaka, Bangladesh \\
\email{\{mohsinulkabir, faria, nafisa13, tasmia, abrarshams, hasan, hasank\}@iut-dhaka.edu}
}
%%%%%%%%%%%%%%%%%%%%%%%%%%%%%%%%%%%%%%%%%%%%%%%%%%%%%%

\maketitle              % typeset the header of the contribution
\begin{abstract}
Progress in mental health research remains constrained by the accessibility of adequate, high-quality data. Annotating mental health data requires a lot of resources and expert monitoring. In this study, we explore the utility of active learning with Human-in-the-Loop labeling approach to reduce the annotation task for identifying signs of depression in people’s social media posts. The data for this study was collected from the \#WorldMentalHealthDay trend on Twitter, which is a popular mental health campaign to raise awareness of mental illness across the global population. From the pool of unlabeled data, we initially labeled a small portion of data to train an LSTM model with GloVe embedding; thereafter, the entire pool was labeled using uncertainty sampling, labeling the least confident data in each cycle. Along with the methodology, we present a high-quality dataset of 3659 samples, with a notable proportion of 22\% of tweets indicating symptoms of depression. We also analyze the language usage of depressed and non-depressed individuals on social media by dissecting the semantic structure of tweets. The quality of the dataset was validated by establishing strong baseline results with state-of-the-art models and word-embedding techniques. The dataset and models for this study have been made publicly available\footnote{\url{https://github.com/mohsinulkabir14/wmhd}}. 

\end{abstract}
\section{Introduction}\label{sec:introduction}

\label{}
According to the World Health Organization (WHO), around 280 million people suffer from depression globally\footnote{\url{https://www.who.int/news-room/fact-sheets/detail/depression}}. However, depression is often left undiagnosed and untreated due to stigma and a lack of effective therapies and sufficient mental health facilities. Approximately half of the global population lives in countries with only two psychiatrists per 100,000 people \cite{bib1}. Because of the recent global threat of COVID-19 pandemic, an increase in anxiety and depression around the world followed as a result of isolation, media information overload, panic buying of necessities \cite{bib2}. The National Institute of Mental Health (NIMH) estimates that 21 million U.S. adults had at least one major depressive episode in 2021 which represents 8.3\% of the U.S. adult population \cite{depression_nimh}. The advent of social media, where many users prefer to discuss their mental health issues on open forums, has opened up new opportunities in this domain by allowing for an abundance of data. With such a large user-base and wealth of data, it is possible to detect mental disorders early, stop self-harm or suicide by examining linguistic patterns, and do much more. Recent attempts to utilize this data include suicide risk analysis \cite{bib3}, detecting severity of depression \cite{bib4}, identifying linguistic features of depression \cite{bib5} etc. Unfortunately, despite the availability of data, making them useful for training a predictive model still remain difficult due to cost, time or lack of expert personnel. One of the essential components for building such models is high-quality, large-scale, annotated datasets \cite{bib6}. However, depending on self-labeled data or unsupervised clustering might lead to oversimplification and a lack of clinical efficacy \cite{bib7}.

It is indisputable that the wealth of user data present in social media holds the potential for detecting mental health conditions. However, the absence of ideal ground truth standards poses a challenge to realizing this potential. The manual annotation of such data demands significant effort and the involvement of domain experts. One potential remedy for this challenge is the application of Active Learning \cite{sculley2007online,settles2008analysis}, as evidenced by its successful use in various domains to mitigate the annotation burden and facilitate the creation of large-scale datasets \cite{crowd2014active}. Active learning tries to annotate as few samples as possible while optimizing the model’s overall performance gain. It periodically chooses new instances to be labeled by a human annotator and adds them to the training dataset to improve the learner’s performance on unseen data. The uncertainty-based selection or uncertainty sampling \cite{lewis1995sequential} is the most commonly used active learning method which measures the uncertainties of unlabeled data and chooses the ones to be annotated by human annotators. Lewis \cite{bib8} first introduced a pool-based active learning method with uncertainty sampling for classification and applied it to a text-domain using logistic regression. 

This study aims to contribute to this domain by (1) proposing a methodology for constructing mental health datasets adopting an uncertainty-based active learning (AL) algorithm with minimal human annotation intervention and (2) producing and publishing a high-quality dataset comprising 3659 English tweets that are labeled as non-depressive or depressive. Table \ref{tab:dataset_sample} demonstrates a sample of the proposed dataset. Our goal is to utilize active learning (AL) to reduce the amount of human involvement required to produce large-scale annotated datasets in the mental health domain. The Active Learning algorithm with uncertainty sampling used in this work produced solid baseline results with a minimal number of active learning cycles and a decreasing number of hand-labeled samples per cycle, indicating the effectiveness and precision of our proposed method. The remainder of the paper is structured as follows: Section \ref{sec:lit_review} reviews related work. Sections \ref{sec:methodology} and \ref{sec:dataset_property} describe the methodology and dataset properties, respectively. Section \ref{sec:results} presents the classification experiments. Finally, limitations, conclusions and future work are discussed in Sections \ref{sec:limitation} and \ref{sec:conclusion}.

\begin{table}

    \centering
    \captionsetup{justification=centering}
    \caption{Representative Samples from the Proposed Dataset}
    \label{tab:dataset_sample}
    \begin{tabular}{p{4cm} p{8.00cm}} 
        \toprule 
        \colorbox{lime!60}{Non-depressive} & To every world leader tweeting about \#WorldMentalHealthDay: Funding mental health services is always better than tweeting about it. \\
        \midrule
        \colorbox{red!55}{Depressive} & Hoping and praying to not feel like giving it all up on next year's \#WorldMentalHealthDay\\

        \bottomrule
    \end{tabular}
\end{table}

% The remaining sections of the paper are structured as follows: Section \ref{sec:lit_review} outlines the motivation and background of this study. The overall methodology, data collection, and dataset development procedure are described in Section \ref{sec:methodology}. Summary statistics and analysis of the data are presented in Section \ref{sec:dataset_property}. The baseline classification models for this dataset and classification results are demonstrated in Section \ref{sec:results}. Finally, Section \ref{sec:limitation} and \ref{sec:conclusion} conclude the current study by addressing the limitations and discussing future directions.

%\begin{eqnarray}
%\label{eq:schemeP}
	%\mathrm{P_Y} = \underbrace{H(Y_n) - H(Y_n|\mathbf{V}^{Y}_{n})}_{S_Y} + \underbrace{H(Y_n|\mathbf{V}^{Y}_{n})- H(Y_n|\mathbf{V}^{X,Y}_{n})}_{T_{X\rightarrow Y}},
\section{Related Work}\label{sec:lit_review}
%The accessibility and abundance of data inspired many studies regarding mental illness detection through social media.%
Even though the quality of data still remains in question, the accessibility and abundance of data through social media fueled many studies regarding mental illness detection. One of the earliest such works by Moreno et al. \cite{bib9} analyzes the Facebook statements made by college students that met the Diagnostic and Statistical Manual’s (DSM) requirements for a Major Depressive Episode (MDE) or a symptom of depression. According to their findings, 25\% of the college students’ Facebook posts are compliant with the criteria for depression symptoms. Similarly, De Choudhury et al. \cite{bib10} explored the potential to use social media to detect Major Depressive Disorder (MDD) and utilized behavioral cues to build an SVM classifier to estimate the risk of depression. In their study, Park et al. \cite{bib11} explored a variety of evidence to support the claim that data from online social networks can be useful for identifying users’ depressive moods. Extensive research has been conducted in this domain over the past decade. These studies inspired us to create a mental health dataset where the data was collected from social media. Coppersmith et al. \cite{bib12} used statistical classifiers to differentiate users with various disorders and conducted both an LIWC (Linguistic Inquiry Word Count) analysis and an open-vocabulary analysis to capture language features relevant to those disorders. LIWC, a psychometric analysis tool, has been used in mental health research by many \cite{bib13}. Mental illness detection from text data can be divided into two primary categories: topic modeling \cite{tsugawa2015recognizing,resnik2015beyond,preoctiuc2015mental} and use of linguistic features \cite{de2013social,howes2014schizophrenia,shen2017detecting}. There are clear benefits of using topic modeling, as demonstrated by \cite{resnik2015university,preoctiuc2015mental} at the CLPsych 2015 Shared Task – these systems provided strong signals relevant to mental health, and some intuitive groupings of words without significant manual intervention \cite{coppersmith2015clpsych}. Latent Dirichlet Allocation (LDA) \cite{blei2003latent} has also been used in a handful of mental illness detection research \cite{mitchell2015quantifying,shen2017detecting,nguyen2014affective,schwartz2014towards,resnik2015beyond}. In this study, a qualitative analysis of the LDA has helped us get a deeper insight into the contexts of the two categories.

For automating the annotation task at hand, we investigated two potential techniques that seemed to be promising. The first is the N-Gram technique to detect the polarity of the sentiment of the user and the second one is Active Learning. In the works of Qureshi et al. \cite{bib28} a dataset was created using the reviews of the ten most popular songs on YouTube and it consisted of 369436 reviews. The n-gram technique was also used to find the polarity of the sentiment and to detect depression 9 classification models were used \cite{bib29}. Active learning provides exponential improvements over passive learning in sampling complexity while requiring a comparable number of labeled examples \cite{freund1997selective}. Kranjc et al. demonstrated its superiority in updating sentiment classifiers for Twitter data \cite{kranjc2015active}, while Pohl et al. introduced a novel batch-based active learning algorithm for online data streams \cite{pohl2018batch}. Bouguelia et al. \cite{bouguelia2016adaptive} proposed a new uncertainty measure outperforming conventional ones, and Ahmed et al. \cite{ahmed2021fuzzy} utilized active learning for updating training models and presented a fuzzy classification-based deep attention model. Nguyen et al. explored the efficacy of various uncertainty sampling measures in active learning \cite{nguyen2022measure}.

For the task of depression detection, we investigated the techniques that were well-established for this purpose. In the works of Adarsh et al. \cite{bib41}, the BERT model was used for depression detection which was pre-trained with Wikipedia text which had an accuracy of 0.636 and a weighted F1 score of 0.638. Similarly, Chenhao et al. \cite{bib42} proposed a visual-textual Multimodal Learning technique where the BERT model was used to detect signs of depression from texts extracted from social media. The task of depression detection has also been addressed using the LSTM model which has performed better compared to other baseline models for both balanced and imbalanced datasets \cite{bib43}. The performance of sequential and nonsequential models has also been analyzed for measuring the latency of depression detection by Farig et al. \cite{bib44} where the SVM model compared to the GRU model had a higher latency and at the same time was much more accurate.

Based on the aforementioned evidences, we aimed to use active learning to reduce the annotation task instead of N-Gram as the task at hand is much more complex compared to just detecting the polarity of emotion. Moreover, we chose three algorithms to detect depression which are LSTM, BERT, and SVM which have proved to work well for the concerned purpose.

\section{Methodology}\label{sec:methodology}

\begin{figure}[ht]
    \centering
    \includegraphics[scale= 0.53]{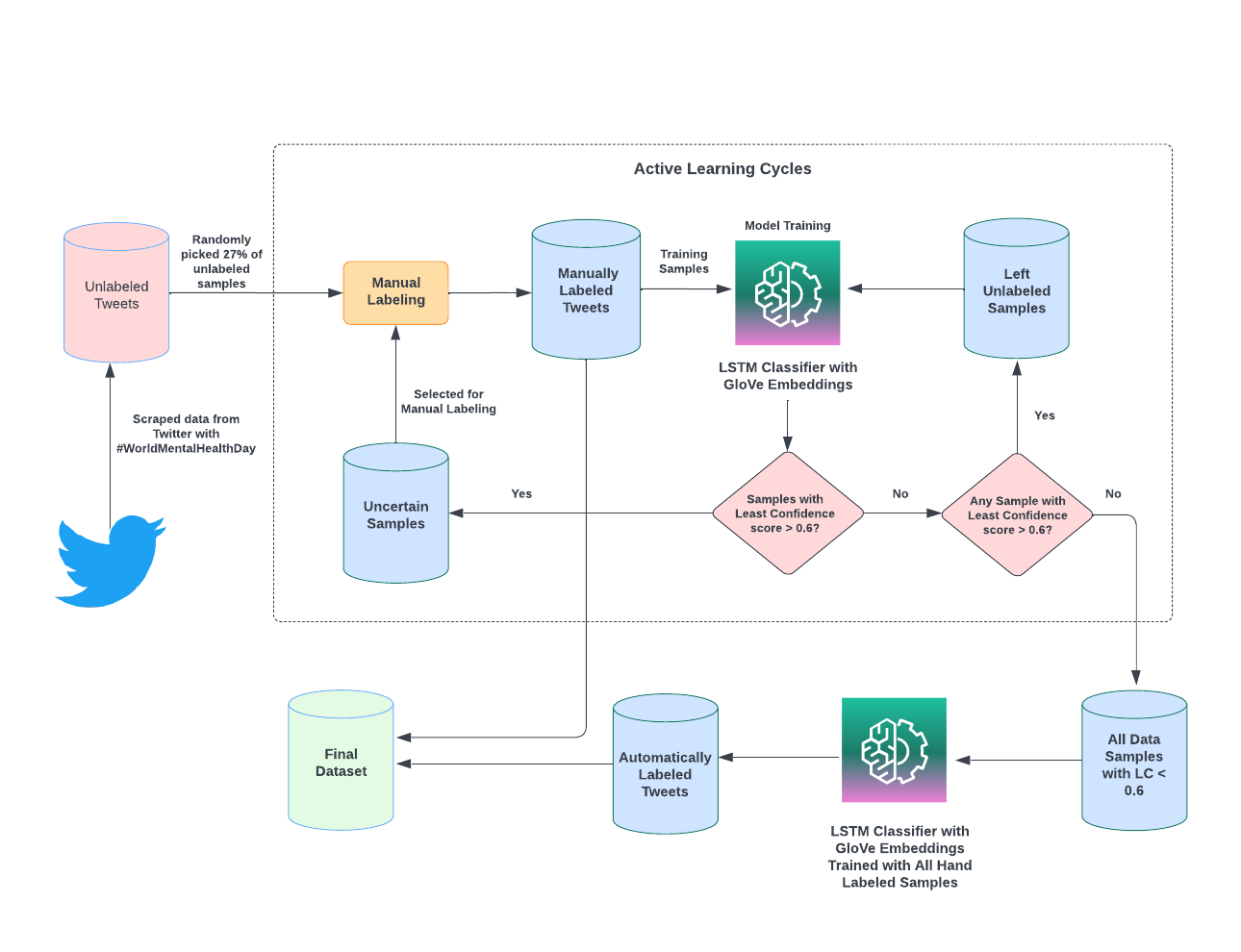}
    \captionsetup{justification=centering}
    \caption{Overview of the Active Learning Process to Annotate the Dataset}
    \label{fig:overview}
\end{figure}

Our methodology involves meticulous data collection from Twitter, recruiting annotators who are trained by expert psychologists to ensure the clinical precision of the dataset, and implementing cycles of the active learning algorithm with a human-in-the-loop approach. The entire process is visually depicted in Figure \ref{fig:overview}.
\newpage
\justify\textbf{Data Collection}\\
TWINT\footnote{\url{https://github.com/twintproject/twint}} was used to collect data for this study using the \#WorldMentalHealthDay keyword from Twitter. Non-English and repeating tweets were removed from the initial pool of 18000 tweets. A total of 3659 unlabeled tweets remained after the filtering process. For the first stage of active learning, a small portion ($\sim$27\%) of the data pool was randomly selected and hand-labeled by the annotators (Label 0 for non-depressive tweet, Label 1 for depressive tweet).\\\\

%%%%%%%%%%%%%%%%%%%%%%%%%%%%%
\begin{figure*}[h]
    \centering
    \begin{subfigure}{0.45\textwidth}
         \centering
         \includegraphics[width= 1\textwidth]       {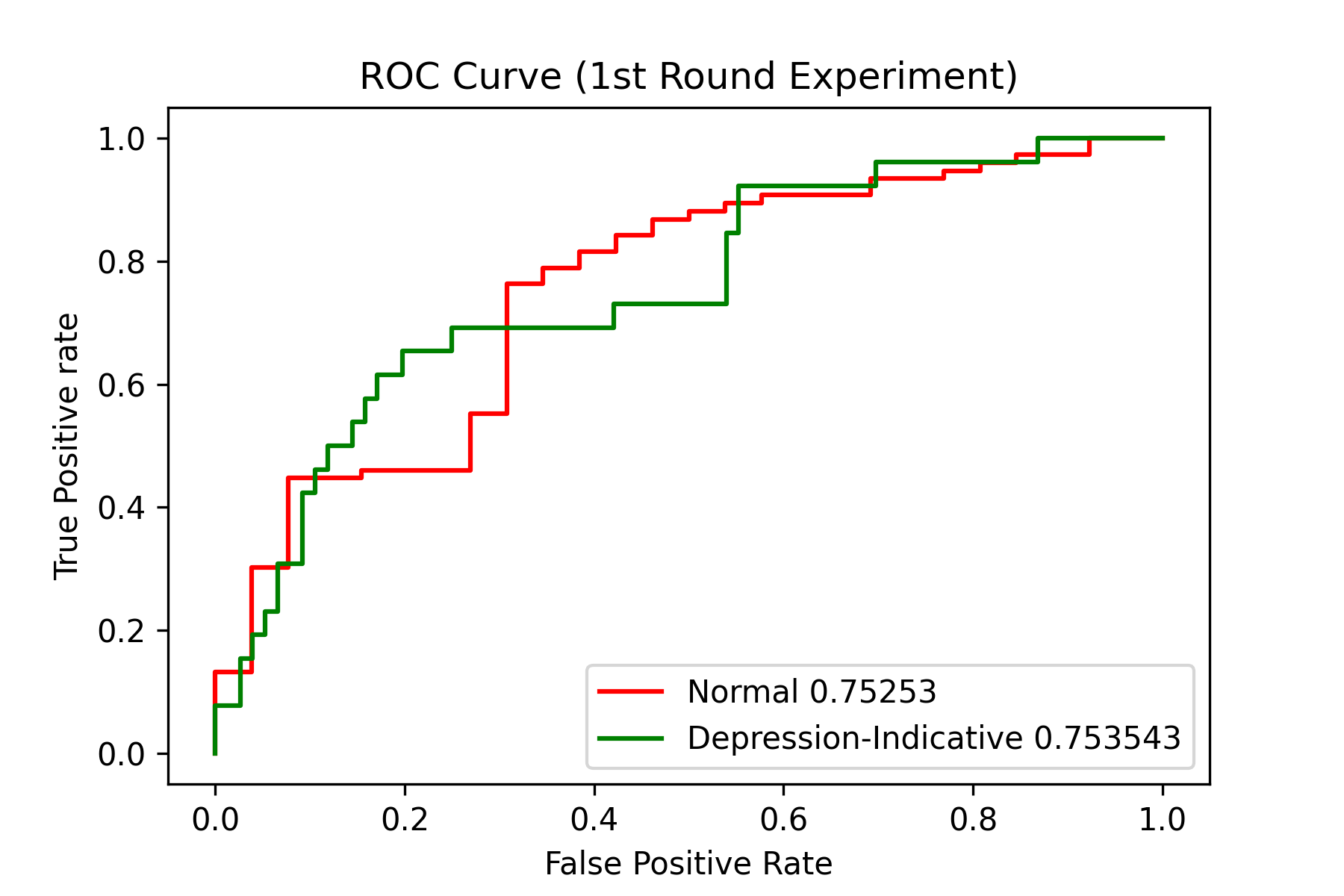}
         \captionsetup{justification=centering}
         \caption{After 1st Round Training}
        \label{fig:roc_sub4}
    \end{subfigure}
    \begin{subfigure}{0.45\textwidth}
         \centering
         \includegraphics[width= 1\textwidth]{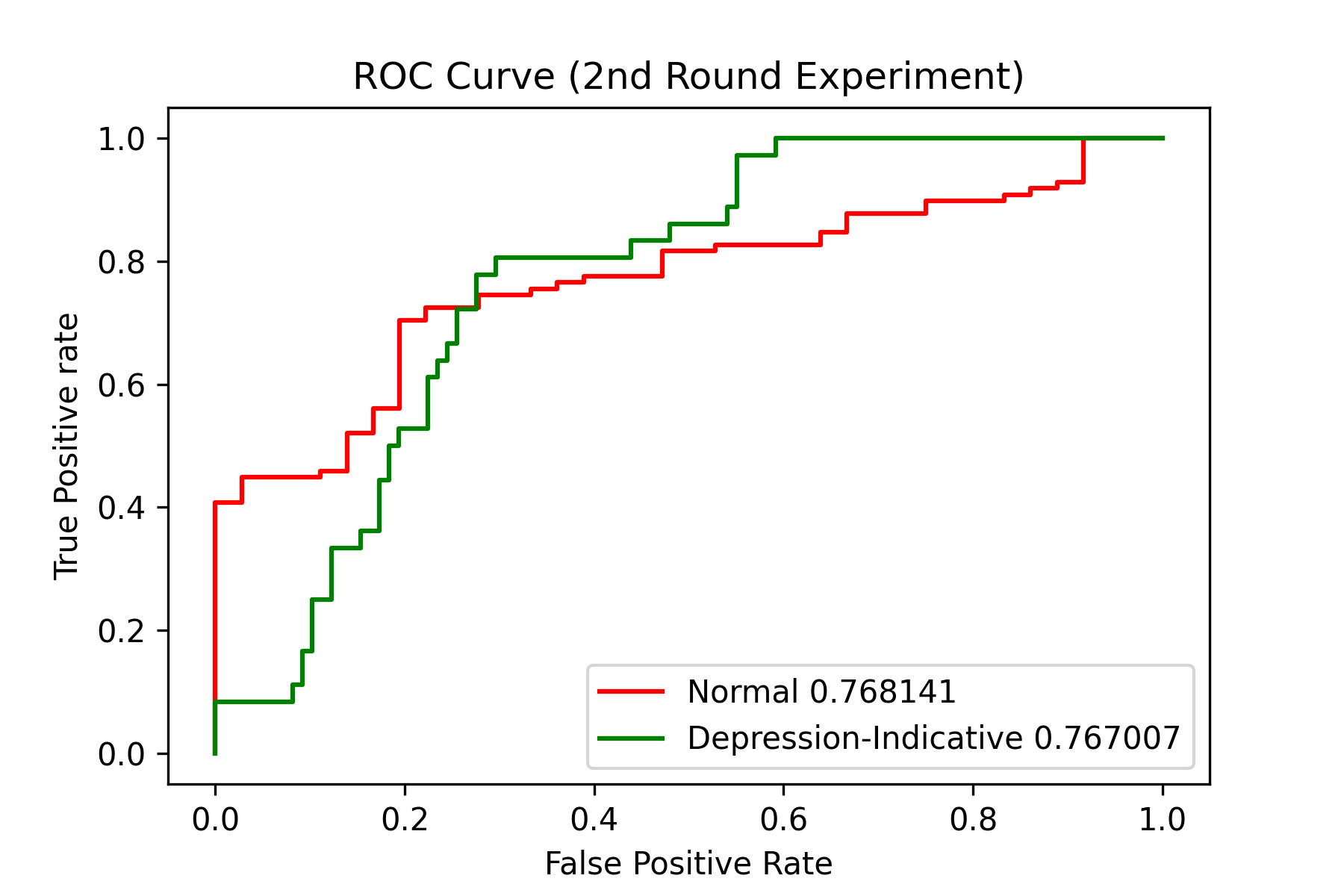}
         \captionsetup{justification=centering}
        \caption{After 2nd Round Training}
        \label{fig:roc_sub3}
    \end{subfigure}
\\
    \begin{subfigure}{0.45\textwidth}
        \centering
        \includegraphics[width= 1\textwidth]{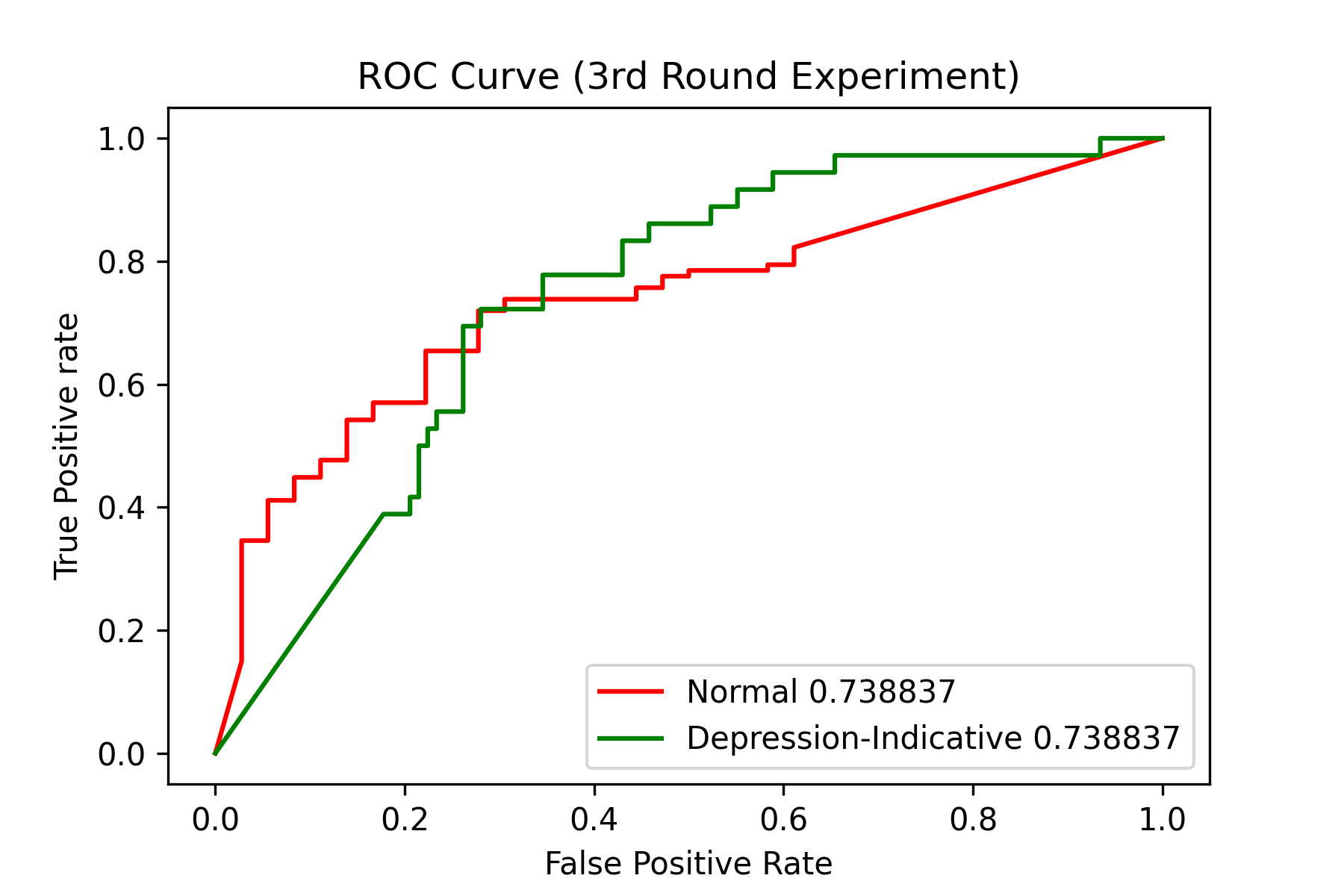}
        \captionsetup{justification=centering}
        \caption{After 3rd Round Training}
        \label{fig:roc_sub1}
    \end{subfigure}
    \begin{subfigure}{0.45\textwidth}
        \centering
        \includegraphics[width= 1\textwidth]{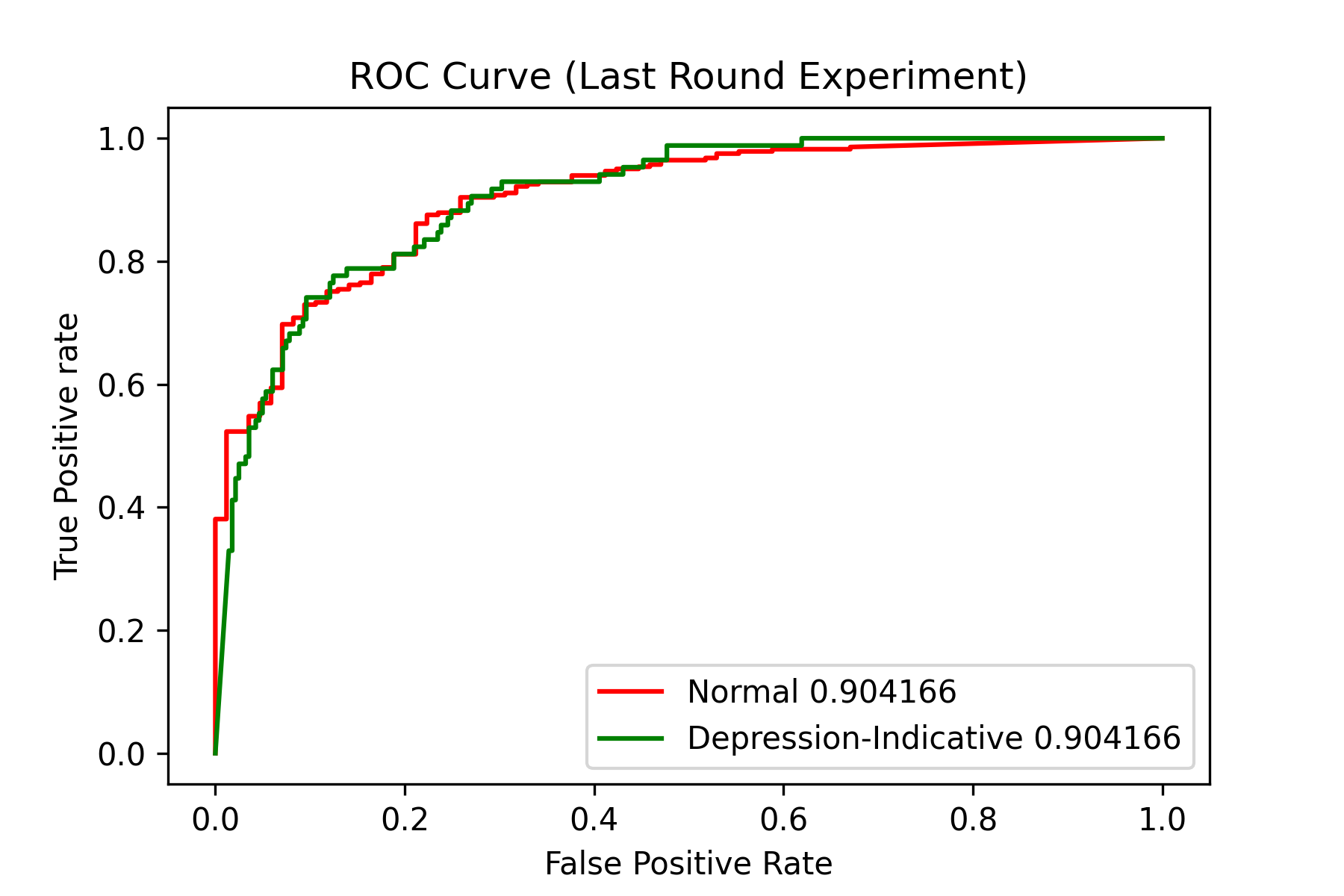}
        \captionsetup{justification=centering}
        \caption{After Last Round Training}
        \label{fig:roc_sub2}
    \end{subfigure}
\captionsetup{justification=centering}
\caption{ROC Curves in Different Stages of Active Learning}
\label{fig:roc_az}
\end{figure*}
%%%%%%%%%%%%%%%%%%%%%%%%%%%%%%%%%%%%%%%%%%%%%%%%%%%%%%%%%%%%

\justify \textbf{Data Annotation}\\
The annotation guideline was designed by following the characteristics of depressed and non-depressed tweets provided by Kabir et al. \cite{bib4}, which was based on a well-established clinical assessment method known as the Diagnostic and Statistical Manual of Mental Disorders, Fifth Edition (DSM-5) \cite{dsm5} and was carried out under the supervision of two expert clinical psychologists. The dataset in this study was labeled based on these annotation instructions, which involved assigning two labels:

\begin{itemize}
    \item \textbf{Non-depressive:} A non-depressive tweet expresses a person's joy or delight, or makes a generalized statement about depression that does not reflect the person's own mental state and shows no symptoms of depression. 

    \item \textbf{Depressive:} Tweets that contain symptoms of hopelessness, feelings of guilt or despair, difficulties concentrating at work, a loss of interest in activities, a sudden disinterest in socializing, a lack of motivation, insomnia (a medical condition where people feel difficulty to fall asleep, staying asleep or they wake up too early), and reckless behavior (such as alcohol and drug abuse) are depressive tweets. 
\end{itemize}

Under the supervision of a professional psychologist, the annotation was completed by three experienced annotators who had previously annotated mental health data. The annotators were privately contacted and received compensation. The collaborating psychologist reviewed each annotator's work after each cycle and eliminated any incorrect entries. Due to the expert psychologist's involvement, the inter-annotator agreement score was not calculated.\\\\
\textbf{Active Learning Cycles}\\
As previously mentioned, approximately 27\% of the unlabeled samples were randomly selected for the first phase of the active learning algorithm. The active learning algorithm with uncertainty sampling developed for this study is depicted in Algorithm \ref{alg:al}.

%%%%%%%%%%%%%%%%%%%%%%%%%%%%%%%%%%%%%%%%%%%%%%%%%%%%%%
%% This declares a command \Comment
%% The argument will be surrounded by /* ... */
\begin{center}
\tiny
\SetKwComment{Comment}{/* }{ */}
\SetKwHangingKw{Input}{Input:}
\SetKwHangingKw{Initialize}{Initialize:}
\ResetInOut{Input} 
\RestyleAlgo{ruled}
\begin{algorithm}[h]
\caption{Active Learning with Uncertainty Sampling}
\label{alg:al}
\Input{\( \mathcal{U} \)\textrightarrow unlabeled dataset, \( \mathcal{L} \)\textrightarrow labeled data for training, \( \theta \)\textrightarrow classification model}

\LinesNumbered
\Initialize{Use  \( \mathcal{L} \) to train the initial classifier \( \theta \)}
\vspace{3pt}
\textbf{Repeat}\\
\begin{enumerate}
\itemsep-0.5em
    \item Use the current classifier \( \theta \) to predict class probabilities of all unlabeled samples \( \mathcal{U} \).
    \vspace{5pt}
    \item Calculate Least Confidence (\( \phi_{LC} \)) score to select \textit{m} most informative \\unlabeled samples, and hand label them.  
    \vspace{5pt}
    \item Augment \( \mathcal{L} \) with these new \textit{m} samples, and remove them from \( \mathcal{U} \).
    \vspace{5pt}
    \item Use  \( \mathcal{L} \) to retrain the current classifier \( \theta \).
\end{enumerate}
\textbf{Until} all samples from \( \mathcal{U} \) overcome the threshold Least Confidence (\( \phi_{LC} \)) score.\\

Automatically label the remaining samples from \( \mathcal{U} \) based on their predicted class probability score by \( \theta \). \\

\KwRet{\( \mathcal{L} \)}
\end{algorithm}
    
\end{center}
%%%%%%%%%%%%%%%%%%%%%%%%%%%%%%%%%%%%%%%%%%%%%

An LSTM classifier with GloVe embedding was trained with these hand-labeled data after further preprocessing, such as text lower-casing and removing punctuations. The trained classifier was used to predict the class probability of all the unlabeled data. Afterward, a handful of samples from the unlabeled data pool were picked for hand-labeling where the classifier was most uncertain in predicting the class label (uncertainty sampling). Least Confidence score (\( \phi_{LC} \)) was used as the uncertainty measure where a higher (\( \phi_{LC} \)) score implies that the classifier is more uncertain about the sample. The least confidence score for a particular sample can be written as: 

 \begin{align}\label{form:lc}
     \text{Least Confidence (\( \phi_{LC} \)) }   = \frac{n(1- argmax\: 
       P_\theta(\hat{y}|x))}{n-1}
 \end{align}
 
 In formula \ref{form:lc}, \( argmax\: P_\theta(\hat{y}|x)\) represents the highest predicted probability for a sample from the probability distribution $P_\theta(y|x)$ given by the classification model $\theta$. The numerator of the equation calculates the least confidence by taking the difference between 1 (indicating 100\% confidence) and the probability of the most confidently predicted label for each item. This score is then normalized by multiplying by $n/n-1$, where $n$ denotes the number of classes, which in our case is 2.

The Least Confidence (\( \phi_{LC} \)) score for each sample was calculated using formula \ref{form:lc}, and samples with a \( \phi_{LC} \) score larger than 0.6 were chosen for hand-labeling. This threshold was selected based on manual inspection, as it provided the optimal number of most informative samples—those the model is most uncertain about—for hand-labeling in the subsequent cycle. These newly annotated samples were then combined with the initial set of hand-labeled samples, and the LSTM classifier was retrained on this augmented dataset to predict the class probabilities of the remaining unlabeled data. This active learning process was continued till there were no samples left whose \( \phi_{LC} \) score crossed the threshold value. The whole active learning algorithm is depicted in Algorithm \ref{alg:al}.

%%%%%%%%%%%%%%%%%%%%%%%%%%%%%%%%%%%%%%%%%%%%%%%%
\begin{table}[h]

\centering
\captionsetup{justification=centering}
\caption{Active Learning Cycles}\label{tab:tab_handlabeled}
 \begin{tabular}{p{5.7cm} p{3.85cm}} 
\toprule \textbf{Phase} & \textbf{Hand-labeled Tweets}  \\ \midrule
Initial Stage & 1014 \\
After First Round Prediction & 323\\
After Second Round Prediction & 182\\
After Third Round Prediction & 126\\
\midrule
Total Hand-Labeled Tweets & 1645 (45\%)\\
\bottomrule
\end{tabular}
\end{table}
%%%%%%%%%%%%%%%%%%%%%%%%%%%%%%%%%%%%%%%%%%%%%%%

After 3 complete active learning cycles, most of the samples were automatically labeled based on a very high class-probability and no samples were left that crossed the threshold \( \phi_{LC} \) score, resulting in a dataset of 3659 annotated tweets, of which only 1645 ($<$45\%) were hand-labeled. Table \ref{tab:tab_handlabeled} gives the annotation summary for each cycle. Figure \ref{fig:overview} shows the overview of the whole Active learning process that was used to annotate the dataset. Figure \ref{fig:roc_az} illustrates how the Receiver Operating Characteristic (ROC) curves evolved after each cycle of active learning, where gradual improvement throughout the rounds indicates the classifier's overall improved performance in distinguishing between the two classes.

\section{Dataset Properties}\label{sec:dataset_property}

Following the completion of the active learning cycles and annotation process, the final label of all tweets was determined based on their class probability score. Consequently, the proposed dataset obtained 807 tweets that indicated depression and 2852 depressive or non-depressive tweets, for a total of 3659 tweets. A detailed overview of the dataset is provided in Table \ref{tab:dataset_stat}. 
%%%%%%%%%%%%%%%%%%%%%%%%%%%%%%%%%%%%%
\begin{table}[h]
\small
\centering
\captionsetup{justification=centering}
\caption{General Overview of the Proposed Dataset}
\label{tab:dataset_stat}
\begin{tabular}{p{4.7cm} p{2.85cm} p{2.85cm}}
\hline
                 & \textbf{Non-depressive}  & \begin{tabular}[c]{@{}l@{}} \textbf{Depressive}\end{tabular} \\
\hline
\# of Tweets        & 2852    & 807                                                              \\
Avg. Word Length & 17.94   & 24.14                                                            \\
Word Count       & 51170   & 19480                                                            \\
Vocabulary Size  & 7175    & 3455                                                             \\
Ratio            & 77.94\% & 22.06\%                                                          \\ \hline
\end{tabular}
\end{table}
%%%%%%%%%%%%%%%%%%%%%%%%%%%%%%%%%%%%%%%%%%%%%%%%%%%%%%%
As seen from the table, depressive tweets are smaller in portion, but their average length is significantly larger than non-depressive tweets. Due to their limited quantity, depressive tweets contain fewer unique words and have a smaller vocabulary size. To gain a deeper understanding of these two categories of tweets, the lexical and semantic structure of the tweets were analyzed.
% \textbf{Language Usage in Non-depressive \& Depressive Tweets}\\

\begin{table}[t]
\centering
\scriptsize
\captionsetup{justification=centering}
\caption{Class-wise Prevalent LDA Topics and Representing Words in the Dataset}
\label{tab:lda_topics}
\begin{tabular}{ll}
\hline
\textbf{Non-depressive}                                                  & \textbf{Depressive}                                   \\ \hline
{\color[HTML]{34FF34} Topic\#1 Mental Health Awareness}          & {\color[HTML]{FE0000} Topic\#1 Daily Life Adversities}           \\ \hline
\begin{tabular}[c]{@{}l@{}}0.046*“mental” + 0.041*“health” +\\ 0.026*“today” + 0.023*“feel” +\\ 0.014*“life” + 0.014*“matter” +\\ 0.013*“want” + 0.012*“need” +\\ 0.011*“help” + 0.011*“people”\end{tabular} &
  \begin{tabular}[c]{@{}l@{}}0.025*“hard” + 0.024*“year” +\\ 0.023*“thing” + 0.021*“know” +\\ 0.017*“make” + 0.016*“people”+\\ 0.016*“work”+ 0.015*“life”+\\ 0.015*“anxiety”+ 0.015*“come”\end{tabular} \\ \hline
                                                                 &                                                                  \\ \hline
{\color[HTML]{34FF34} Topic\#2 Emotional Well-Being}             & {\color[HTML]{FE0000} Topic\#2 Long-Term Struggles}              \\ \hline
\begin{tabular}[c]{@{}l@{}}0.060*“okay” + 0.030*“feel” +\\ 0.025*“go” + 0.021*“know” +\\ 0.021*“kind” + 0.019*“time” +\\ 0.017*“help” + 0.016*“love” +\\ 0.014*“remember” + 0.013*“remind”\end{tabular} &
  \begin{tabular}[c]{@{}l@{}}0.034*“year” + 0.028*“depress” +\\ 0.028*“help” + 0.025*“today” +\\ 0.022*“feel” + 0.018*“anxieties”+\\ 0.016*“health” + 0.016*“want” +\\ 0.016*“start” + 0.015*“mental”\end{tabular} \\ \hline
                                                                 &                                                                  \\ \hline
{\color[HTML]{34FF34} Topic\#3 Social Support and Mental Health} & {\color[HTML]{FE0000} Topic\#3 Coping with Mental Health Issues} \\ \hline
\begin{tabular}[c]{@{}l@{}}0.059*“health” + 0.058*“mental” +\\ 0.027*“love” + 0.024*“people” +\\ 0.022*“need” + 0.018*“help” +\\ 0.015*“today” + 0.015*“happy” +\\ 0.013*“import” + 0.012*“support”\end{tabular} &
  \begin{tabular}[c]{@{}l@{}}0.046*“mental”+ 0.039*“health”+\\ 0.029*“year” + 0.024*“depress”+\\ 0.024*“life” + 0.020*“anxieties” +\\ 0.019*“help” + 0.019*“like”+\\ 0.019*“struggling” +\\ 0.018*“therapist”\end{tabular} \\ \hline
\end{tabular}
\end{table}

%%%%%%%%%%%%%%%%%%%%%%%%%%%%%%%%%%%%%%%%%%%%%%

%%%%%%%%%%%%%%%%%%%%%%%%%%%%%%%

% \begin{figure*}[]
%     \centering
%         \begin{subfigure}{0.4\textwidth}
%             \centering
%             \includegraphics[scale=0.25]{normal_wc.png}
%             \captionsetup{justification=centering}
%             \caption{Non-depressive Tweets}
%             \label{fig:normal_wc}
%         \end{subfigure}
%         \begin{subfigure}{0.4\textwidth}
%             \centering
%             \includegraphics[scale=0.25]{depressed_wc.png}
%             \captionsetup{justification=centering}
%             \caption{Depressive Tweets}
%             \label{fig:depressed_wc}
%         \end{subfigure}

% \captionsetup{justification=centering}
% \caption{Wordclouds Representing Most Frequent Terms and Their Frequency in Non-depressive \& Depressive Tweets}
% \label{fig:wordcloud}
% \end{figure*}
% %%%%%%%%%%%%%%%%%%%%%%%%%%%
% \justify The wordclouds presented in Figure \ref{fig:wordcloud} provide a visual summary of the most frequent salient words and their significance in the two categories of tweets. The word clouds indicate that both categories share many common terms, but a closer look into the wordcloud for depressive tweets reveals additional terms related to feelings of desperation, such as ``struggling'', ``depression'', and ``illness''. In order to further explore the relationships between these terms, the underlying themes, and the context in which terms were used, topic modeling was conducted on this dataset using Latent Dirichlet Allocation (LDA).\\ 
%%%%%%%%%%%%%%%%%%%%%%%%%%%%%%%%%%%%%%%%%%%

Table \ref{tab:lda_topics} presents the three leading LDA topics, as well as the probability distribution of words across those topics for each category of the dataset. Depressive topics are indicated in red, while non-depressive topics are indicated in green. A qualitative analysis of the identified LDA topics showed that common lexicons were utilized in various contexts for the two categories. Some terms were used to make generalized statements about mental health issues in \textit{Non-depressive} class, such as ``Mental Health Matters!'', whereas the same terms were used to describe personal mental health concerns in \textit{Depressive} category. This observation suggests a significant difference in language usage between individuals without symptoms of depression and those exhibiting depressive symptoms, which merits further investigation and is beyond the scope of the current work.

\section{Classification Experiments}\label{sec:results}
The choice of baseline models, evaluation metrics, and classification performance on the dataset are discussed in this section.
\subsection{Baseline Models}
\begin{figure}[h]
    \centering
    \includegraphics[scale=0.5]{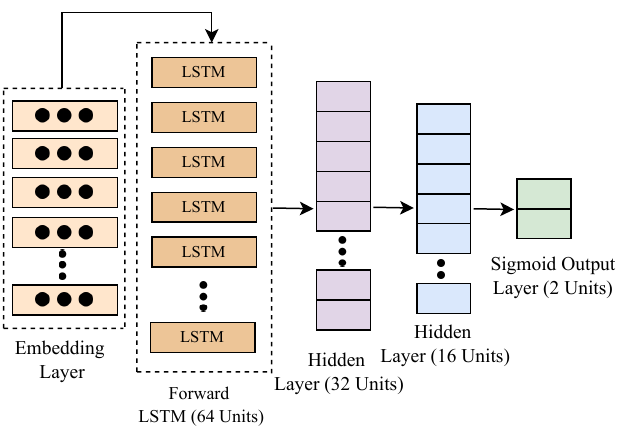}
    \captionsetup{justification=centering}
    \caption{Architecture of the LSTM Network}
    \label{fig:lstm_architecture}
\end{figure}

Several baseline models were implemented to validate the utility of the dataset. For our baseline models, SVM, LSTM, and BERT were used with a combination of different feature-extraction techniques. The details of the implementations are discussed in the next few sections.\\\\
\textbf{Support Vector Machine (SVM)}\\
SVM attempts to construct a hyperplane that best divides multidimensional data points into their prospective classes and is effective for binary classification \cite{cortes1995support}. For our experiment, SVM was used with Tf-Idf and BoW (Bag of Words) features. GridSearchCV was used to tune the hyperparameters for the SVM model. A linear kernel with a \textit{C} value of 0.9 was used to fine-tune SVM for Tf-Idf, while the classifier for the BoW features selected a similar kernel with a \textit{C} value of 0.42.\\\\
\textbf{Long Short Term Memory (LSTM)}\\
LSTMs are a type of Recurrent Neural Network which was introduced to solve the vanishing gradient problem and effectively capture long-term dependencies even in noisy sequential data as they can learn to bridge minimal time lags in excess of 1000 steps \cite{hochreiter1997long}. Two word-embedding techniques, Word2Vec \cite{mikolov2013efficient} and GloVe \cite{pennington-etal-2014-glove} were used to produce word-embeddings to train the LSTM \cite{hochreiter1997long} model. The word embedding layer was fed to an LSTM layer with 64 hidden units, then two dense layers of 32 and 16 units, respectively, and lastly a sigmoid layer which gave the output whether the input sentence is depressive or not. The overall architecture of the model is illustrated in Figure \ref{fig:lstm_architecture}. Adam optimizer was used with binary cross-entropy as our loss function. The model was trained for 10 epochs and early stopping was incorporated to prevent overfitting.
%%%%%%%%%%%%%%%%%%%%%%%%%%%%%%%%%%%%%%%%%%%%%%%%%%%
%%%%%%%%%%%%%%%%%%%%%%%%%%%%%%%%%%%%%%%%%%%%%%%%%%%

\justify\textbf{Fine-tuning BERT}\\
We also fine-tuned BERT \cite{devlin2018bert}, a pre-trained language model for the English language using mask language modeling, due to the recent success of BERT in various downstream NLP tasks.  Prior studies have demonstrated that achieving excellent classification performance in diverse downstream tasks, such as text categorization, question-answering, summarization, and sentiment analysis of social media posts \cite{moshkin2020application}, is possible by fine-tuning transformer-based models like BERT. This success can be attributed to the pre-training of these models on a substantial amount of unlabeled data, utilizing self-supervised learning.

\subsection{Classification Performance}

To train and evaluate the model, the dataset was divided into 80\% for training and 20\% for testing. Additionally, 10\% of the training set was set aside for validation. This resulted in 2,635 samples for training, 232 samples for validation, and 790 samples for testing. All of the experiments were done using Python 3.7 and ran for 10 epochs on Google Colaboratory. Well-known evaluation metrics such as  Precision, Recall, and F1-score were calculated to demonstrate the performance. 
\newline
%%%%%%%%%%%%%%%%%%%%%%%%%%%%%%%%%%%%%%%%%%%%%%%%%%%%
\begin{table*}[h]
\footnotesize
\centering
\captionsetup{justification=centering}
\caption{Results of Classification Experiments}\label{tab:baseline}
 \begin{tabular}{p{3.5cm} p{2.5cm} p{1.6cm} p{1.3cm} p{1.5cm}}  
\toprule \textbf{Model} & \textbf{Class} & \textbf{Precision}  & \textbf{Recall}  & \textbf{F1-score}    \\ \midrule
\multirow{2}{*}{SVM-{\fontfamily{qcr}\selectfont tf-idf}} & Non-depressive & 0.83     & 0.98 & 0.90 \\
 & Depressive & 0.81 & 0.25 & 0.38 \\ 
\hline
\multirow{2}{*}{SVM-{\fontfamily{qcr}\selectfont bow}} & Non-depressive & 0.85 & 0.94 & 0.89 \\
 & Depressive &  0.67 & 0.43 & 0.52  \\ 
\hline
\multirow{2}{*}{LSTM-{\fontfamily{qcr}\selectfont word2vec}} & Non-depressive & 0.87   & 0.89   &   0.88  \\
 & Depressive &  0.60   &   0.54    &  0.57   \\ 
\hline
\multirow{2}{*}{LSTM-{\fontfamily{qcr}\selectfont GloVe}} & Non-depressive & 0.91      & 0.88    &  0.90  \\
 & Depressive &  0.61    &  0.70  &    0.65   \\ 
 \hline
\multirow{2}{*}{BERT{\fontfamily{qcr}\selectfont (base-cased)}} & Non-depressive & 0.89  &    0.94  &    0.91  \\
 & Depressive &  0.74   &   0.61  &    0.67    \\  
\bottomrule
\end{tabular}
\end{table*}
%%%%%%%%%%%%%%%%%%%%%%%%%%%%%%%%%%%%%%%%%%%%%%%%%%%
The class-wise classification performance of the baseline models is illustrated in Table \ref{tab:baseline}. The BERT{\fontfamily{qcr}\selectfont(base-cased)} model outperforms all other models with a decent margin. Pre-trained language models like BERT, with its underlying architecture built on transformers, can capture long-range dependencies and contextual information, which is important for accurately understanding the meaning of a sentence or passage \cite{vaswani2017attention}. Fine-tuning a pretrained BERT model on the proposed dataset has enabled the model to leverage its learned knowledge to make accurate predictions on new, unseen test data. LSTM model with GloVe embedding also demonstrates good performance in differentiating between the categories in our dataset. SVM with handcrafted features like BoW or Tf-Idf also achieves decent result but falls short compared to the contextual embeddings. This discrepancy likely stems from the fact that while handcrafted features can capture certain syntactic elements, they fail to grasp the coherent meaning of sentences \cite{gonzalez2020comparing}. On the other hand, as a word-embedding technique, GloVe has a benefit over Word2Vec, as it does not only rely on local statistics (local context information of words), but also incorporates global statistics (word co-occurrence) to obtain word vectors \cite{pennington-etal-2014-glove}.

\section{Limitations}\label{sec:limitation}
One of the challenges of this study was to avoid individual bias while hand-labeling the tweet samples. Given the geographical and cultural separation between the source of the tweets and the annotators' location, the annotation process may have been subject to clear cultural and geographic biases. To minimize this bias, the annotators were reminded several times throughout the annotation process to avoid their personal judgment and strictly follow the guidelines for hand labeling. Another consideration is that a user posting a depressive tweet does not necessarily indicate that they are experiencing depression. Our research centers on identifying the characteristics of depressive tweets rather than attempting to quantify the user's mental state, which would require an analysis of their behavioral patterns over time.

\section{Conclusion and Future Work}\label{sec:conclusion}
This work constructs a minimally human-intervened dataset on depression detection by introducing an active learning approach with uncertainty sampling and incorporating a Human-in-the-Loop labeling methodology. Drawing data from the \#WorldMentalHealthDay trend on Twitter, we present a dataset encompassing 3659 tweets with less than 45\% samples being hand-labeled. Despite the modest scale of our dataset, it has yielded relatively high results, underscoring the potential efficacy of our approach. 
Future work can involve exploring various uncertainty sampling techniques to identify the most effective methods for different annotation scenarios. Moreover, a larger, meticulously curated dataset incorporating diverse perspectives and contributions from annotators of varied cultural and geographic backgrounds can enhance the robustness and cultural sensitivity of our methodology.

\end{document}